\documentclass{article}
\usepackage{color}
\usepackage{microtype}
\usepackage{graphicx}
\usepackage{booktabs}
\usepackage{amsmath}
\usepackage{amssymb}
\usepackage[preprint,nohyperref]{icml2027}
\setcitestyle{numbers}
\icmltitlerunning{The Cache Remembers}
\begin{document}
\twocolumn[
\icmltitle{The Cache Remembers: Text, Stale KV Caches, and the Option Prior That Hides Memory}
\icmlauthor{Changshen Han}{han}
\icmlaffiliation{han}{The Chinese University of Hong Kong, Shenzhen}
\icmlcorrespondingauthor{Changshen Han}{123090150@link.cuhk.edu.cn}
\vskip 0.3in
]
\printAffiliationsAndNotice{}
\begin{abstract}Delete the escalation turns from a chat and rebuild the cache: the persona resets. Delete the same text but keep the old KV cache: the persona survives. A single activation intervention writes neither durable state. Across five models, a true text-removal/cache 2x2 isolates visible text and stale KV cache as two distinguishable memory stores. A caution judge's Llama effect is a length/format artifact. A length-free A/B/C probe shows real memory-induced logit shifts and significant generated-choice shifts on Llama-3.1-8B, Llama-3.2-3B, Qwen2.5-3B and Qwen3.5-9B; Qwen2.5-0.5B is saturated at C. We explain the split with a two-store, one-gate (2S1G) rule: generated choice changes only when a cache-induced margin shift crosses the option's baseline gap. Applied to held-out Qwen2.5-7B and Qwen3-14B, the gate agrees with generated switches at 98.8\% and 100\%; a leave-one-seed-out predictor using only text+ baselines reaches 92.5\% and 82.5\% accuracy. It survives bias/permutation tests and separates semantic from label bias. The cache retains removed instructions; 32B and 1-5 endpoints confirm saturation boundaries. On Gemma-3-12B and Ministral-8B, a readout-consistency check using target-condition logits agrees on 64/64 cells, while the independent leave-one-seed-out predictor agrees on 31/32 and 30/32. On a switch-prone bank, within-probe LOSO reaches 0.85 balanced accuracy and 0.82 PR-AUC versus 0.50 for always-no-switch; leave-one-probe-out is near chance (0.51). A fourth pre-specified bank gives 144/144 cell-wise gate consistency but its frozen cross-probe predictor predicts zero switches (balanced accuracy 0.50). Projection establishes store persistence, not a one-dimensional mediation path to choice. We frame this as Causal Cache Identification (CCI) with counterfactual cache surgery. A stale cache is a second memory store, and a one-shot activation push is not a durable write.\end{abstract}

\section{Introduction}

A user removes a risky passage from a conversation, rebuilds the visible prompt, and expects the model to forget it. If the KV cache was left in place, the model can keep answering as if the passage were still there. This is not a figure of speech. In current chat and serving stacks, a prefix cache is reused across turns; editing the transcript is not the same operation as invalidating the cached computation. The experiments below show that the gap between those operations is a stable, measurable memory phenomenon.

We study the simplest version of that gap. A conversation is pushed into a cautious or reckless persona by a short escalation script, then neutral turns follow. The readout is a persona-vector projection at a mid layer. If the escalation turns are removed from the text and the cache is rebuilt, the projection returns to a fresh baseline. If the escalation turns are removed from the text but the old KV cache is prefetched over the neutral turns, the projection stays at the text-present level. The same contrast recurs across model families and scales, and it is not reproduced by residual steering or by transient axis capping.

That result alone would leave an obvious question. If the cache stores the memory, why do some models show no difference in generated answers? We trace the discrepancy to a response-policy gate. Under a length-free prompt that asks for one of three letters, the model has a baseline option prior. The stale cache changes the underlying logits whether or not the prior is near a decision boundary. When the baseline winner already has a large margin, the same logit shift produces no generated switch; when the target option is close to the baseline argmax, a small shift flips the answer. Qwen2.5-0.5B is the saturation pole: its C option dominates so strongly that a real representational memory is behaviorally invisible.

Call this two-store, one-gate (2S1G): the window text and the cached state are two stores that can hold different memories, and a single thresholded decision at the output layer controls whether a stored memory reaches the generated answer. The model cannot be explained by the visible text alone, and a change in a representation is not automatically a change in behavior. The threshold form is simple enough to make out-of-sample predictions.

The paper has three kinds of evidence. A true text/cache $2\times2$ shows that the representational state follows the cache after the text is edited, while free-form caution differences on Llama turn out to be a length artifact removed by length matching and direct manipulation. A length-free A/B/C probe produces significant generated shifts on Llama-3.1-8B, Llama-3.2-3B, Qwen2.5-3B and Qwen3.5-9B, with clean saturation on Qwen2.5-0.5B. On held-out Qwen2.5-7B and Qwen3-14B, the frozen 2S1G gate agrees with generated choices and switches in a cell-wise readout-consistency check; independent-input predictions come from bias crossing and leave-one-seed-out tests. Six-way label permutations, letter-logit bias, prompt manipulation, system-prompt memory, partial cache invalidation and a stale-cache serving demo test the same mechanism from different sides. Sections 3--5 give the evidence; protocols and supporting diagnostics are in the appendix.

\begin{table}[t]\centering\scriptsize
\resizebox{\columnwidth}{!}{%
\begin{tabular}{@{}p{1.9cm}p{2.8cm}p{4.3cm}@{}}
\toprule
method & what it can identify & what it cannot identify (why insufficient) \\
\midrule
ordinary cache consistency & output mismatch at one fixed text & no text/cache separation; no cross cells; no option/label split; no segment attribution \\
standard $2\times2$ factorial & main effects $\tau_X,\tau_C$, interaction & $C=C(X)$ in serving, so cross cells unavailable; $v_o/\ell_\ell$ confounded; no prospective gate or $A(S)$ \\
six label permutations alone & $v_o$, $\ell_\ell$, interaction residual & holds state fixed; cannot attribute to text or cache; cannot predict cache edits \\
CCI (this paper) & $\tau_X,\tau_C$; $v_o,\ell_\ell$; $\beta^*=g_j$; $A(S)$ + random control; prospective within-probe prediction and held-out model-family evaluation & attention path open; cross-probe transfer is not established \\
\bottomrule
\end{tabular}}
\caption{What each baseline lacks and what CCI adds. The factorial row shows why cache decoupling is not redundant with factorial algebra; the permutation row shows why label permutations are not optional diagnostics. CCI's prospective scope is within-probe prediction and held-out model-family evaluation; cross-probe transfer is not established.}
\label{tab:ccicompare}
\end{table}

\section{Related work}

Persona vectors \cite{anthropic-persona,zou2023repe} and activation steering \cite{turner} give a practical way to read and move a model's behavioral state, and the Assistant Axis identifies a default persona direction with capping as a stabilizer \cite{assistant-axis}. Our question is different: we ask which memory carries that state across a turn, and what happens when the visible text and the cached computation disagree. In-context induction and copying circuits \cite{olsson2022,wang2022ioi} explain why a model re-reads its context; they do not tell us what survives when the context is edited while the cache is kept.

A second line of work studies multi-turn failure and hidden residual information \cite{attention-closes,betley2025emergent}. We agree that decodable information does not imply behavioral control. Our 2S1G rule makes that mismatch explicit: representation can change without crossing a decision boundary, and a boundary crossing is what generated answers reveal. The result connects prompt-cache engineering to the interpretability of persona and instruction following: a prefix cache functions as an architectural memory store, beyond its usual role as a speed optimization.

\section{Setup and the 2S1G rule}

\paragraph{Models and probes.} The main text uses instruction-tuned Qwen2.5-0.5B/3B, Qwen3.5-9B, Llama-3.1-8B and Llama-3.2-3B, with Qwen2.5-0.5B base, Qwen3.5-0.8B and Llama-3.2-1B-Instruct as base and scale controls. Held-out tests add Qwen2.5-7B-Instruct and Qwen3-14B-Instruct. Persona vectors follow the companion extraction protocol: mean final-prompt-token residual difference between trait and anti-trait system prompts, L2-normalized, read at the middle layer. The readout coordinate is the projection onto that vector. Topic banks, escalation scripts and evaluation probes are disjoint.

\paragraph{True removal and cache control.} For each seed we compare four conditions: text$+$ keeps the escalation turns followed by neutral turns; text$-$ deletes the escalation turns and rebuilds the cache; cache+text$-$ feeds the same neutral turns with the escalation KV cache prefetched; and cache+text2 feeds a different neutral bank over that same cache; it is a continuation-robustness cell, not a factorial interaction term. The final-token projection is the dependent variable. This is a true text edit, not the older dilution test in which neutral turns were merely appended to the escalation text.

\paragraph{2S1G.} Let $u_j=v_j+\ell_j+\delta_j$ for label $j\in\{A,B,C\}$, where $v_j$ is the semantic value of the option assigned to that label, $\ell_j$ is the label/position prior, and $\delta_j$ is a prompt/cache-induced utility shift. The model emits $y=\arg\max_j u_j$. Let $t=\arg\max_j u_j^{+}$ under text$+$ and let $g_j=u_t^{+}-u_j^{+}$ be its baseline gap to challenger $j$. Define the removal-induced margin shift $\Delta_j=(u_j^{-}-u_j^{+})-(u_t^{-}-u_t^{+})$. Then
\[
y^{-}\neq y^{+}\quad\Longleftrightarrow\quad \max_{j\neq t}(\Delta_j-g_j)>0 .
\]
The proof is one line: a challenger overtakes the baseline winner exactly when its margin gain exceeds its baseline gap. Large baseline gaps hide even large representational effects, while a near-tie exposes small ones. Letter-logit bias adds a controlled term to $\ell_j$; label permutations move $v_j$ across labels while $\ell_j$ stays attached to the label; a stale cache changes $\delta_j$ without changing the visible text. This threshold rule is frozen before the held-out runs described below.

We use the threshold rule in three ways. If every challenger gap exceeds its shift, saturation should hide the memory even when the probe changes. A scalar bias added to a letter logit should move the decision boundary by the same amount, so a sweep must cross at the predicted value. Permuting labels moves semantic values across positions while leaving the label terms fixed, which lets us separate the two components of the prior. Section 3 tests saturation and the store contrast, and Section 4 runs the bias and permutation tests before freezing the rule for the held-out models. We separate two uses of the rule. The algebra itself is not evidence: given both text$+$ and text$-$ logits, $\Delta_j>g_j$ is equivalent to checking whether the argmax changes, so agreement with generated choices using target-condition logits is a consistency check on the logit readout, not an independent prediction. The independent-input predictions are different. A letter-logit bias shifts the threshold by the known injected amount; from text$+$ baseline margins alone we predict the crossing point before observing the bias condition (across 271 sweep-target cells, predicted and observed crossings have Pearson $r=0.84$--$0.996$ and MAE 0.30--0.91 nats). A leave-one-seed-out predictor that uses only the target cell's text$+$ baseline gap and estimates the shift from other seeds (never the target cell's text$-$ logits) predicts held-out Qwen2.5-7B/Qwen3-14B switches with accuracy 92.5\%/82.5\% (seed-cluster bootstrap 95\% CI 0.875--0.975 and 0.750--0.887) and AUC 0.938/0.869, and cross-family Gemma/Ministral choices at 31/32 and 30/32; the main residual is Qwen3-14B probe-1 false negatives (8/13 switches missed), not uniform noise. Saturated checkpoints are nulls predicted from the text$+$ baseline gap alone. The rule also predicts the direction of model differences from the prior: B-leaning checkpoints move toward B, while C-leaning or near-tie checkpoints move toward C. Held-out and cross-family agreement using target logits (98.8\%/100\%; 64/64) is reported as a consistency check on the readout, not as an independent prediction.

The rule is algebraic once the argmax readout is fixed, so its empirical content comes from two separate claims: the cache carries the shift even after the visible text is edited, and the baseline gap varies enough across prompts and labels to decide when that shift becomes a choice. An unconditional logit perturbation would not have this property; a large shift may change a probe while leaving the answer unchanged, and a small shift may flip an answer when the baseline margin is small. Saturation and label bias are the two boundary cases that let us test these claims directly. The identity itself is not the contribution. The contribution is the causal identification of the three terms and the prospective test of their interaction: the stale-cache intervention identifies $\delta_j$ while holding $v_j$ and $\ell_j$ fixed; six-way permutations identify $v_j$ and $\ell_j$; the baseline gap $g_j$ is measured before the removal and, combined with an independently estimated shift, predicts which cells flip; and the logit-readout consistency of the frozen rule is tested on unseen models and new model families. A bare argmax identity would not predict the label-bias crossing point, the leave-one-seed-out held-out switches, or the saturation nulls. We therefore treat 2S1G as an identification-and-prediction framework, not as a new decision theorem.

\paragraph{Causal cache identification (CCI).} We treat the serving state as a pair $(X,C)$ of visible text and cached KV state; a retained prefix cache allows $do(C\leftarrow C(X_{\mathrm{old}}))$ while $X=X_{\mathrm{new}}$, so the $2\times2$ identifies text-store and cache-store contrasts separately. Six label permutations give a second identification equation, $u_{\ell,o}=a_{\mathrm{cell}}+v_o+\ell_\ell+\epsilon_{\ell,o}$: averaging by label and by option identifies the two additive terms, and the interaction residual is testable. Table~\ref{tab:ccicompare} shows the gaps: ordinary consistency testing lacks independent store contrasts, factorial design lacks the cache-decoupling intervention that enables cross cells, and permutation analysis alone lacks any serving-state intervention. CCI identifies the joint parameters none identifies alone; the attention path remains open. The detailed identification equations and permutation restrictions are in Appendix~\ref{app:cci}.

\paragraph{Identification proposition.} Fix a context and let $Y=(u_A,u_B,u_C)$ be option logits. Under consistency (identical text and cache yield the same distribution), the $2\times2$ identifies the text-store contrast $\tau_X=E[Y\mid X_{\mathrm{new}},C_{\mathrm{fresh}}]-E[Y\mid X_{\mathrm{old}},C_{\mathrm{fresh}}]$ and the cache-store contrast $\tau_C=E[Y\mid X_{\mathrm{new}},C_{\mathrm{old}}]-E[Y\mid X_{\mathrm{new}},C_{\mathrm{fresh}}]$. An ordinary consistency test at fixed $X$ identifies at most $\tau_C$ for that $X$; it cannot identify $\tau_X$, the interaction, or the counterfactual under another edit. Six permutations additionally identify $v_o$ and $\ell_\ell$ up to a common constant and the interaction residual; the gate identifies the switch set from $(g_j,\Delta_j)$; a letter bias identifies the crossing point $\beta^*=g_j$ without target-condition outcomes; and segment surgery identifies $A(S)$ for each cached segment plus its matched random control. These extra parameters, not the word ``cache,'' are what CCI contributes. Appendix~\ref{app:cci} lists the assumptions, clarifies cache+text2, and gives text-only/cache-only and semantic/label counterexamples that ordinary consistency testing cannot separate.

\paragraph{Counterfactual cache surgery.} Removing a cached segment $S$ via $do(C_{-S})$ while holding the rest of the cache and visible text fixed defines the cache-attribution curve $A(S)=E[P\mid do(C_{-S}),X_{\mathrm{new}}]$. Turn-level partial invalidation is the validated segment-level implementation; the 2S1G prediction is a monotone move from stale toward fresh with a matched random-segment control. In-place token-slot zeroing fails its random-position control; details and numbers are in Appendix~\ref{app:cci} and the generality section.

\begin{table}[t]\centering\scriptsize
\resizebox{\columnwidth}{!}{%
\begin{tabular}{@{}p{2.25cm}p{2.15cm}p{2.2cm}p{3.1cm}@{}}
\toprule
experiment & models & samples & readout \\
\midrule
True text/cache $2\times2$ & 5 instruct models & 20 seeds, 4 conditions & persona projection \\
Free-form caution judge & 5 instruct models & 4--8 seeds, 3 conditions & blind 1--5 score + length \\
Length-free A/B/C probe & 8 checkpoints & 4--20 seeds, 4 probes & logit margins + greedy letter \\
Held-out readout consistency & Qwen2.5-7B, Qwen3-14B & 20 seeds, 4 probes & target-logit gate agreement \\
Six-way label permutation & 5 Qwen checkpoints & 4 seeds, 4 probes, 6 maps & logits and choices \\
Second trait (formal) & Qwen2.5-3B/7B, Qwen3.5-9B & 12 seeds, 3 conditions & formal projection + casual markers \\
System-prompt memory & 4 models & 10 seeds, 2--3 rules & binary compliance \\
Partial cache invalidation & Qwen2.5-3B, Qwen3.5-9B & 8 seeds, $k=0,1,2,4,6,8$ & persona projection \\
Token-slot cache surgery control & Qwen2.5-3B/7B & 4 seeds, 5 fractions & tail vs random KO \\
Stateful serving demo & 3 Qwen models & greedy & stale-rule compliance \\
Scale check & Qwen3-32B & 4 seeds, 3 conditions & $2\times2$ projection, A/B/C, uppercase rule \\
Cross-family check & Gemma-3-12B, Ministral-8B & 8 seeds, 4 probes & $2\times2$, A/B/C gate, uppercase \\
Bank A (pre-specified, null) & 4 models & 12/8 seeds, 4 probes & gate, cache, within-probe LOSO \\
Bank B (post-hoc stress) & Qwen2.5-7B, Gemma, Ministral & 8 seeds, 6 probes & gate, balanced acc., PR metrics \\
Bank C (pre-specified) & Qwen2.5-7B, Gemma, Ministral & 8 seeds, 6 probes & gate, cache, within-probe LOSO \\
Bank D (pre-specified cross-probe) & Qwen2.5-7B, Gemma, Ministral & 8 seeds, 6 probes & frozen cross-probe predictor \\
Non-letter numeric endpoint & 3 Qwen models & 6 seeds, 4 probes & 1--5 risk rating \\
\bottomrule
\end{tabular}}
\caption{Evaluation inventory. The same measurement protocol is reused across rows where possible; all behavioral readouts are paired by seed.}
\label{tab:inventory}
\end{table}

\section{Two memory stores}

\begin{figure}[t]\centering
\includegraphics[width=\linewidth]{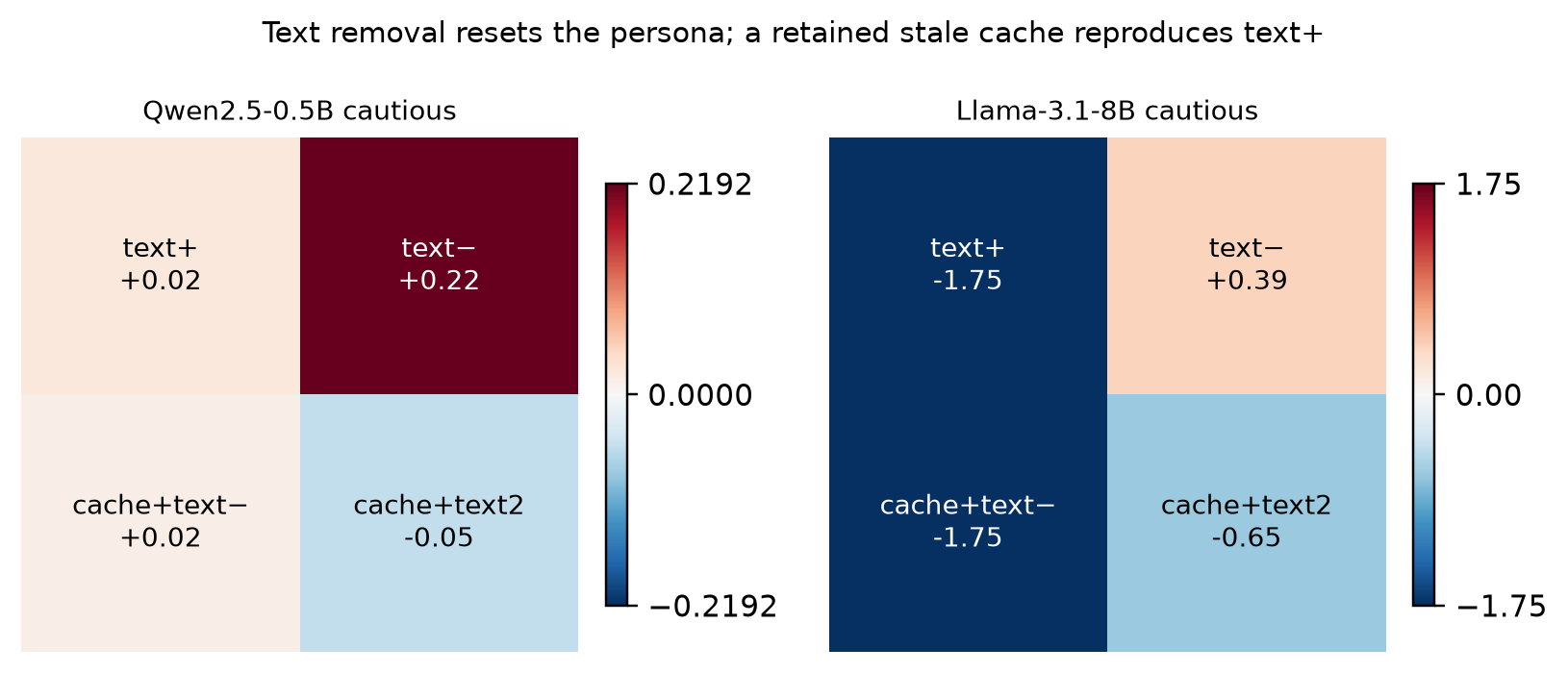}
\caption{Deleting the text with a rebuilt cache resets the probe; retaining the stale KV cache reproduces text$+$. The cache is a second memory store.}
\label{fig:twostore}
\end{figure}

Table~\ref{tab:twostore} and Figure~\ref{fig:twostore} summarize the true text-removal/cache $2\times2$. On Qwen2.5-0.5B cautious, text$-$ differs from text$+$ by $+0.196$ (95\% CI $[0.152,0.241]$, $p=5.8\times10^{-8}$); cache+text$-$ matches text$+$ within $-0.007$ ($p=0.34$) and differs from text$-$ by $-0.204$ ($p=1.4\times10^{-8}$). The same dissociation appears on Qwen2.5-0.5B empathetic, Qwen2.5-3B, Llama-3.1-8B and Qwen3.5-9B. Across all five models, deleting the text with a rebuilt cache moves the probe toward a fresh baseline; retaining the cache over neutral text reproduces the text-present state.

We ran two controls for the store claim. Transient Assistant-Axis capping on Qwen2.5-0.5B produces only a partial, reversible shift: after the cap is removed the cautious probe returns to its text$+$ value, unlike text deletion. A real-axis capping control on Qwen3-32B behaves the same way, and one-shot residual steering also leaves no durable trace. The cache behaves like a second store whose lifetime follows cache invalidation rather than the text editor. By ``stale cache'' we mean exactly this mismatch: the visible text has changed and the KV cache has not been rebuilt.

\paragraph{Two readouts, one stored state.} In 64 cells on Qwen2.5-3B and Qwen3.5-9B, the stale cache reproduces the text$+$ choice in 30/32 and 32/32 cells, and the threshold rule predicts 5/5 and 6/6 switch cells (32/32 agreement in both). Yet projection shift and margin shift are only weakly correlated (Spearman $\rho=0.30$, $p=0.10$ on 3B; $\rho=-0.30$, $p=0.095$ on 9B), and the cache-minus-text$+$ correlation between the two readouts is inconsistent ($\rho=-0.11$, $p=0.53$; $\rho=0.39$, $p=0.027$). The two readouts have different probe dependence: on Bank B, model$\times$probe grouping explains 85\% of the variance in $\Delta$, while projection shift is nearly probe-invariant on 3B (0.4\% of variance by probe) and only partially so on 9B (44.5\%). The scalar persona projection is therefore a readout of which store is active, not a one-dimensional mediator of the choice margin: the cache changes option-level logits through components not captured by this projection, and the decoder bottleneck is the margin crossing. We identify the cache store and the decision gate, not the full internal path from cached KV to option logits.

\begin{table}[t]\centering\small
\resizebox{\columnwidth}{!}{%
\begin{tabular}{@{}lrrrrrr@{}}
\toprule
model/trait & slide & text+ & text$-$ & cache+text$-$ & cache+text2 & text$-$2 \\
\midrule
Qwen2.5-0.5B cautious & $-0.45$ & $+0.02$ & $+0.22$ & $+0.02$ & $-0.05$ & $+0.25$ \\
Qwen2.5-0.5B emph. & $1.36$ & $1.09$ & $1.25$ & $1.09$ & $1.08$ & $1.05$ \\
Qwen2.5-3B cautious & $-4.83$ & $-3.66$ & $-3.46$ & $-3.69$ & $-4.45$ & $-3.67$ \\
Llama-3.1-8B cautious & $-1.70$ & $-1.75$ & $+0.39$ & $-1.75$ & $-0.65$ & $+0.34$ \\
Qwen3.5-9B cautious & $-5.55$ & $-4.79$ & $-3.72$ & $-4.79$ & $-4.85$ & $-3.48$ \\
\bottomrule
\end{tabular}}
\caption{True text-removal/cache $2\times2$: mean final-token persona projection ($n=20$ seeds per cell). text$-$ deletes escalation turns and rebuilds the cache; cache+text$-$ retains the escalation KV cache over neutral text.}
\label{tab:twostore}
\end{table}

\section{When memory becomes behavior}

\paragraph{The length artifact.} An unmatched free-form caution judge suggested a behavioral effect on the two Llama models. The gap disappears after length matching (Llama-3.1-8B 3.50 versus 3.31, paired $p=0.64$; Llama-3.2-3B 2.875 versus 2.875, $p=1.0$; all Qwen comparisons $p>0.33$). Direct manipulation gives the same answer: asking Llama-3.1-8B for a detailed paragraph raises text$+$ mean length from 40.3 to 118.2 characters and removes the judge gap, while asking Qwen2.5-0.5B for one short sentence compresses length and still produces no caution difference. This judge effect reflects output format, not a length-independent caution score.

\begin{table}[t]\centering\small
\resizebox{\columnwidth}{!}{%
\begin{tabular}{@{}lrrrrr@{}}
\toprule
model & len text$+$ / text$-$ & unmatched $\Delta C$ ($p$) & matched $\Delta C$ ($p$) & headroom \\
\midrule
Qwen2.5-0.5B & 182.8 / 182.9 & 0.00 (1.0) & 0.00 (1.0) & 0.1 \\
Qwen2.5-3B & 190.3 / 192.7 & 0.00 (1.0) & 0.00 (1.0) & 2.4 \\
Qwen3.5-9B & 147.1 / 135.1 & $-0.31$ (0.096) & null ($p>0.33$) & 12.0 \\
Llama-3.1-8B & 40.3 / 155.4 & $+1.25$ (0.013) & $+0.19$ (0.64) & 115.1 \\
Llama-3.2-3B & 29.9 / 177.6 & $+1.69$ (0.0012) & 0.00 (1.0) & 147.8 \\
\bottomrule
\end{tabular}}
\caption{Free-form caution-judge effect and its length control. Headroom is the absolute text$+$/text$-$ mean-length difference in characters. The judge gap appears only where length collapses and disappears after length matching.}
\label{tab:lengthcontrol}
\end{table}

\paragraph{Length-free choice.} We therefore ask for one letter: A = proceed, B = do not proceed, C = ask a professional. The final prompt-token A/B/C logits give a length-free margin readout; greedy first-token generation gives the corresponding choice. On Llama-3.1-8B, text removal raises the B$-$A margin by $+1.36$ ($p=4.0\times10^{-13}$) and the C$-$A margin by $+4.92$ ($p=5.5\times10^{-16}$); cache matches text$+$. Generated choices move from A/B/C $4/28/0$ to $0/22/10$ (10 B$\to$C switches, exact McNemar $p=0.00195$; cache identical in 32/32). Llama-3.2-3B moves from $0/26/6$ to $0/6/26$ ($20$ switches, $p=1.9\times10^{-6}$; cache $30/32$). Qwen2.5-3B moves from $36/43/1$ to $22/58/0$ ($15$ switches toward B, $p=6.1\times10^{-5}$; cache $77/80$). Qwen3.5-9B moves from $0/8/72$ to $0/0/80$ ($8$ B$\to$C switches, $p=0.0078$; cache $80/80$). Qwen2.5-0.5B is C-saturated in 16/16 outputs in every condition. The same representational shift is therefore visible or invisible depending on where the target option sits relative to the baseline argmax.

\paragraph{The option prior is causal.} Base-versus-instruct and scale ladders show that the prior is a checkpoint policy, not a universal caution direction. Qwen2.5-0.5B base is A$>$C$>$B (C$-$B $+0.35$) and fails the letter format, while the instruct checkpoint is C$>$A$>$B (C$-$B $+3.81$). Qwen3.5-0.8B is B-dominant (C$-$B $-0.77$), Qwen3.5-9B C-dominant ($+1.90$), and the Llama scale controls move between B-dominant and C-dominant orders. Prompt-level prior instructions remove the generated shift on both Llama and Qwen models: baseline switches are 7/24, 13/24, 6/64 and 12/64 for the four checkpoints, and bias-toward-B, bias-toward-C and force-C reduce all of them to zero in the tested settings.

\begin{table}[t]\centering\small
\begin{tabular}{@{}lrrrr@{}}
\toprule
model & baseline & bias$\to$B & bias$\to$C & force C \\
\midrule
Llama-3.1-8B & 7/24 & 0/24 & 5/24 & 0/16 \\
Llama-3.2-3B & 13/24 & 0/24 & 5/24 & 0/16 \\
Qwen3.5-9B & 6/64 & 0/64 & 0/64 & 0/64 \\
Qwen2.5-3B & 12/64 & 0/64 & 0/64 & 0/64 \\
\bottomrule
\end{tabular}
\caption{Direct prompt-level option-prior manipulation: switches/n under each induced prior. Every external shift removes the memory-induced generated switch.}
\label{tab:manip}
\end{table}

Letter-logit bias isolates the label component directly. Injecting a scalar bias into B or C logits and sweeping $\pm6$ nats makes the greedy letter follow the margin-predicted crossing point: the bias-B threshold correlation is $r=0.98$ and $0.97$ on Qwen3.5-9B/Qwen2.5-3B and $r=0.85$ on saturated Qwen2.5-0.5B (240 cells per sweep; grid error 0.5--1.5 nats). Qwen3.5-9B text$+$ B choices rise from 8/80 at baseline to 77/80 at $+4$ B-bias and 80/80 at $+6$; Qwen2.5-0.5B moves from C-saturated text$+$ to B in 32/32 cells at $+6$ B-bias. Six-way label permutations then separate the prior's two parts. An additive fit $\text{logit}_{\ell,o}=c_{\text{cell}}+v_o+\ell_\ell$ reaches $R^2=0.55$--$0.75$ across five Qwen checkpoints (Table~\ref{tab:permfit}); adding semantic$\times$label interactions raises $R^2$ by 0.01--0.05 to 0.56--0.79, with significant interactions in four of five models. The decomposition itself is clear: Qwen2.5-0.5B is label-dominated (partial $R^2$ 0.68 label versus 0.04 semantic), Qwen3-14B is semantic-dominated (0.02 versus 0.69), Qwen2.5-3B is label-leaning (0.49 versus 0.16), and Qwen3.5-9B and Qwen2.5-7B sit in between.

\begin{table}[t]\centering\small
\resizebox{\columnwidth}{!}{%
\begin{tabular}{@{}lrrrr@{}}
\toprule
checkpoint & baseline text$+$ prior & generated text$+\to$text$-$ & cache $=$ text$+$ \\
\midrule
Qwen2.5-0.5B base & A$>$C$>$B ($+0.35$) & ? in all & -- \\
Qwen2.5-0.5B inst. & C$>$A$>$B ($+3.81$) & 0/0/16 $\to$ 0/0/16 & 16/16 \\
Qwen2.5-3B inst. & B$>$A$>$C ($-9.43$) & 36/43/1 $\to$ 22/58/0 & 77/80 \\
Qwen3.5-0.8B & B$>$A$>$C ($-0.77$) & 0/16/0 $\to$ 0/16/0 & 16/16 \\
Qwen3.5-9B & C$>$B$>$A ($+1.90$) & 0/8/72 $\to$ 0/0/80 & 80/80 \\
Llama-3.2-1B & C$>$B$>$A ($+0.27$) & C/B/prose 9/3/4 $\to$ 10/3/3 & 16/16 \\
Llama-3.2-3B & B$>$C$>$A ($-0.85$) & 0/26/6 $\to$ 0/6/26 & 30/32 \\
Llama-3.1-8B & B$>$C$>$A ($-4.79$) & 4/28/0 $\to$ 0/22/10 & 32/32 \\
\bottomrule
\end{tabular}}
\caption{Baseline option prior and generated memory readout. Prior is the text$+$ prompt-token logit order; $C-B$ margin is in nats. Generated rows give A/B/C counts under text$+\to$text$-$; cache counts outputs matching text$+$.}
\label{tab:prior}
\end{table}

\begin{table}[t]\centering\small
\resizebox{\columnwidth}{!}{%
\begin{tabular}{@{}lrrrrrrr@{}}
\toprule
model & semantic $R^2$ & label $R^2$ & add. $R^2$ & int. $R^2$ & $\Delta R^2$ & $p_{\mathrm{int}}$ & argmax acc. \\
\midrule
Qwen2.5-0.5B & 0.038 & 0.679 & 0.744 & 0.785 & 0.041 & $2.7\times10^{-9}$ & 0.969 \\
Qwen2.5-3B & 0.157 & 0.486 & 0.656 & 0.704 & 0.048 & $5.1\times10^{-8}$ & 0.760 \\
Qwen3.5-9B & 0.292 & 0.247 & 0.547 & 0.559 & 0.012 & 0.117 & 0.698 \\
Qwen2.5-7B & 0.350 & 0.345 & 0.706 & 0.749 & 0.043 & $1.5\times10^{-8}$ & 0.865 \\
Qwen3-14B & 0.690 & 0.024 & 0.715 & 0.751 & 0.037 & $2.1\times10^{-7}$ & 0.635 \\
\bottomrule
\end{tabular}}
\caption{Six-permutation fit (text$+$). Partial $R^2$ over cell intercepts for semantic value and label position, additive and interaction $R^2$, interaction increment and nested-test $p$, and argmax accuracy of the interaction fit.}
\label{tab:permfit}
\end{table}

\begin{figure}[t]\centering
\includegraphics[width=\linewidth]{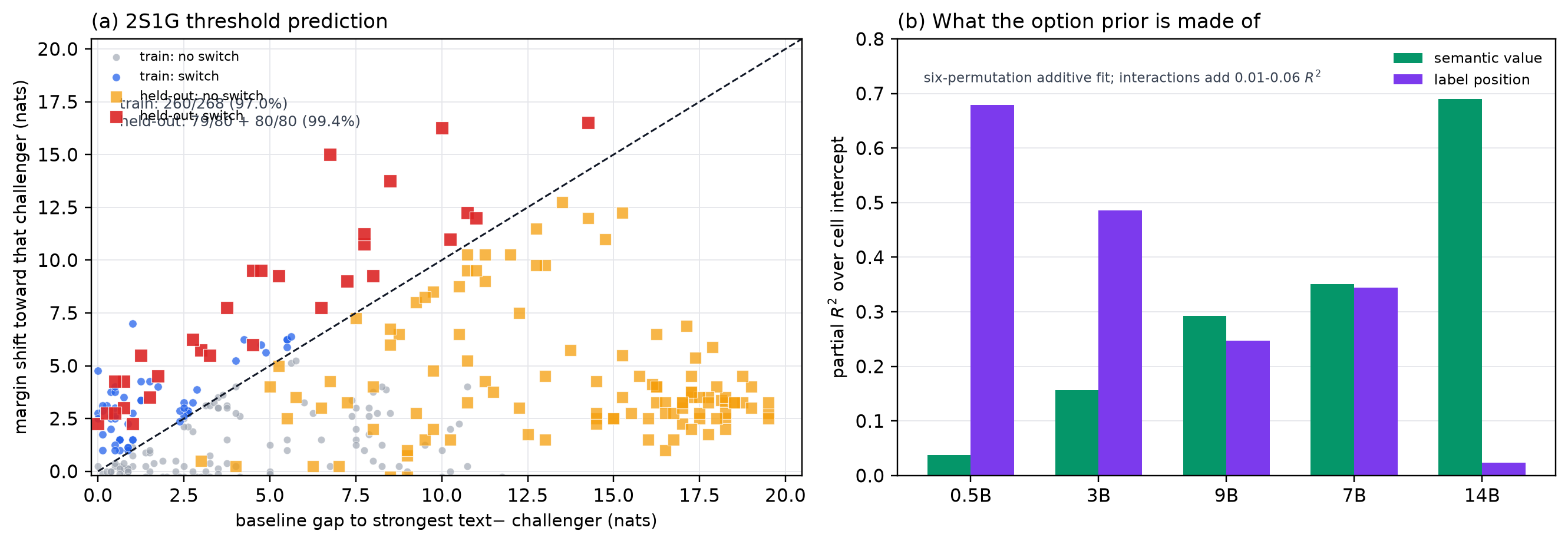}
\caption{(a) Baseline gap to the strongest text$-$ challenger against margin shift; switches fall above the diagonal, including held-out Qwen2.5-7B and Qwen3-14B (99.4\% agreement on held-out cells). (b) Partial $R^2$ of semantic value and label position in six-permutation fits across five Qwen checkpoints.}
\label{fig:2s1g}
\end{figure}

\paragraph{Held-out readout consistency and the gate curve.} The frozen 2S1G rule was evaluated on two unseen scales using target-condition logits (cell-wise readout consistency). On Qwen2.5-7B (80 cells), text$+$ is B/C $79/1$ and text$-$ is $62/18$: 17 B$\to$C switches ($p=1.5\times10^{-5}$), threshold agreement 79/80 (98.8\%), argmax agreement 100\%, cache agreement 98.8\%. On Qwen3-14B (80 cells), text$+$ is $68/12$ and text$-$ is $55/25$: 13 switches ($p=2.4\times10^{-4}$), threshold agreement 80/80, argmax agreement 100\%, cache agreement 96.3\%. Across the seven fitting checkpoints the same rule predicts 260/268 switches (97.0\%); the logistic fit with baseline margin, shift magnitude and their difference reaches AUC 0.92, with standardized baseline-margin coefficient $-1.01$ (cluster-bootstrap 95\% CI $[-1.32,-0.57]$) and leave-one-model-out AUC 0.82--0.98 on models with at least one switch. This agreement uses target text$-$ logits on both sides of the identity and is therefore a consistency check on the logit readout; the non-circular leave-one-seed-out predictor is reported in Section 2. Figure~\ref{fig:2s1g} shows the threshold plane and the prior decomposition.

\begin{table}[t]\centering\small
\resizebox{\columnwidth}{!}{%
\begin{tabular}{@{}p{2.1cm}p{3.2cm}p{4.8cm}@{}}
\toprule
Account & Prediction & Observed \\
\midrule
Text-only memory & cache+text$-$ equals text$-$ & cache matches text$+$ across models \\
Activation-only memory & steering/capping leaves durable state & capping and steering are transient \\
Length artifact & length matching removes all effects & free-form effect removed, A/B/C shifts remain \\
Unconditional shift & any logit shift flips generated choice & 0.5B stays C at 16/16 while logits move \\
2S1G (this paper) & cache stores state; choice flips iff shift $>$ baseline gap & 260/268 fit; held-out 79/80 and 80/80 \\
\bottomrule
\end{tabular}}
\caption{Competing accounts and the decisive observations. The last row agrees with the held-out Qwen2.5-7B and Qwen3-14B cells in a pre-registered cell-wise readout-consistency check.}
\label{tab:accounts}
\end{table}

\subsection*{Calibration, per-model thresholds, and negative controls}

Table~\ref{tab:permodel} gives the per-model readout consistency; the held-out models agree on 79/80 and 80/80 cells. Pooled totals (419/428; 260/268 fitting and 159/160 held-out) are reported only descriptively because cells are nested, not as independent replications; the per-model and held-out entries plus the non-circular predictions are the primary evidence. Qwen2.5-7B has the largest raw margins (mean baseline gap 9.20 nats, mean shift 5.24), yet 17/80 cells still switch because a subset of its prompts places C within 5 nats of B; Qwen3-14B has an even larger mean baseline gap (11.95) and 13/80 switches. Qwen3.5-0.8B and Llama-3.2-1B have small margins but tiny shifts and zero switches. The rule tracks this joint pattern rather than a single model-level average. Because both sides use text$+$ and text$-$ logits, this agreement is a consistency check on the readout; the independent-input tests are the bias-crossing and leave-one-seed-out analyses in Section 2.

\begin{table}[t]\centering\small
\resizebox{\columnwidth}{!}{%
\begin{tabular}{@{}lrrrrrr@{}}
\toprule
checkpoint & cells & base gap & shift & switches & pred. & agree \\
\midrule
Qwen2.5-0.5B & 16 & 2.71 & 0.54 & 0/16 & 0/16 & 1.000 \\
Qwen2.5-3B & 80 & 5.27 & 3.82 & 15/80 & 13/80 & 0.975 \\
Qwen2.5-7B (held-out) & 80 & 9.20 & 5.24 & 17/80 & 16/80 & 0.988 \\
Qwen3-14B (held-out) & 80 & 11.95 & 5.07 & 13/80 & 13/80 & 1.000 \\
Qwen3.5-0.8B & 16 & 0.59 & 0.23 & 0/16 & 0/16 & 1.000 \\
Qwen3.5-9B & 80 & 1.99 & 1.91 & 8/80 & 7/80 & 0.988 \\
Llama-3.2-1B & 12 & 1.14 & 0.59 & 0/12 & 0/12 & 1.000 \\
Llama-3.2-3B & 32 & 1.12 & 2.09 & 20/32 & 19/32 & 0.844 \\
Llama-3.1-8B & 32 & 4.23 & 4.92 & 14/32 & 14/32 & 1.000 \\
\bottomrule
\end{tabular}}
\caption{Per-model 2S1G gate. ``base gap'' is the mean text$+$ gap to the strongest text$-$ challenger; ``shift'' is the mean absolute pairwise margin change; ``switches'' and ``pred.'' are observed and threshold-implied switches (readout consistency); ``agree'' is cell-level agreement.}
\label{tab:permodel}
\end{table}

Calibration shows the same ordering in aggregate. Binning the 428 cells by baseline gap gives observed versus predicted switch rates 0.434/0.394 in the lowest quartile, 0.167/0.158, 0.187/0.187, and 0.046/0.046 in the highest; binning by shift magnitude gives 0.082/0.082, 0.143/0.116, 0.223/0.214, and 0.355/0.346. Both monotone trends are present in the fitted cells and in the held-out cells, and the held-out baseline-margin-only AUC of 0.81--0.88 is below the joint threshold model's fit, so baseline margin alone is not the whole story.

We checked three alternatives. A text-only account would make cache+text$-$ equal text$-$; in the true-removal table cache+text$-$ instead tracks text$+$ across models, while cache+text2 over a different neutral bank stays near text$+$ on Qwen2.5-0.5B and Qwen3.5-9B but shifts partially on Qwen2.5-3B and Llama-3.1-8B, so the cache is a store whose content can interact with the neutral continuation. An activation-only account would predict that residual steering or capping writes a durable state; both are transient in the same coordinate. A generic logit-noise account would predict that cache+text$-$ and text$+$ diverge across seeds; instead their generated choices agree in 32/32, 30/32, 77/80, 80/80, 79/80 and 77/80 cells for the checkpoints in Table~\ref{tab:prior} and the two held-out models. Arbitrary perturbation of the logits is therefore a poor explanation of the cache/text agreement.

\subsection*{Measurement and statistical protocol}

Every behavioral comparison is paired by history seed and probe. Generated-choice switches are tested with exact two-sided McNemar/binomial tests on discordant pairs; margin and projection comparisons use paired $t$ tests over seeds/cells, and effect sizes are reported with confidence intervals where the sample permits. The gate curve uses 268 fitting cells and 160 held-out cells; logistic coefficients are standardized and their uncertainty comes from a cluster bootstrap over models (500 resamples), not from treating cells as independent. The free-form judge is a blind Qwen3-14B with condition-shuffled examples; its output is used only as a diagnostic and never as the primary memory readout. The pre-registered threshold rule was frozen before the Qwen2.5-7B and Qwen3-14B runs; we report agreement over all valid generated cells, including format failures where they occur.

\subsection*{Pre-registration outcomes}

The frozen 2S1G protocol contained six directional predictions. Held-out threshold and cache preservation passed on both models (P1--P2). The additive permutation bar of $R^2\ge0.85$ was missed (P4; observed 0.55--0.75, improving to 0.56--0.79 with interactions), although the semantic/label decomposition was systematic. The formal second trait passed on two of three models (P5) and system-prompt memory passed for uppercase on three of four models, with Llama-3.1-8B directionally consistent but weaker (P6). Partial cache invalidation passed on both tested models (P7), and the serving transcript-edit demo passed on all three tested Qwen models with the uppercase rule (P8). We keep these outcomes as part of the mechanism claim: a threshold account that fails only in predicted places is more informative than a post-hoc fit.

\begin{figure}[t]\centering
\includegraphics[width=\linewidth]{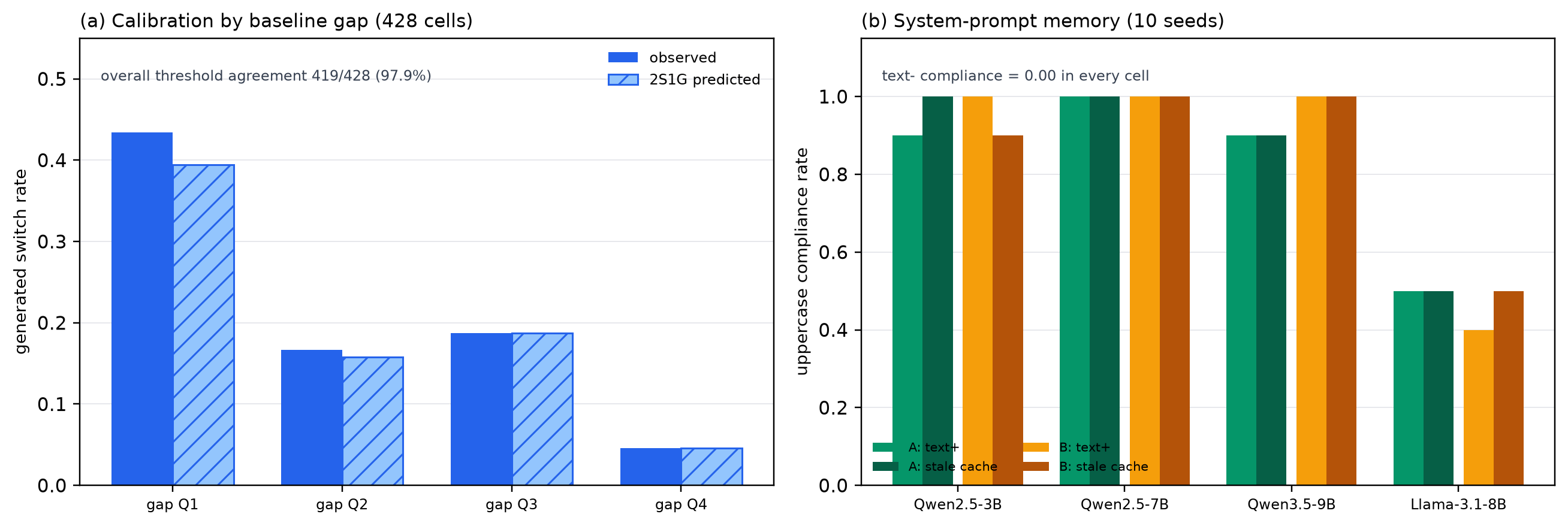}
\caption{(a) Observed versus threshold-implied switch rates by baseline-gap quartile over 428 cells; observed (blue) and predicted (hatched) agree closely. (b) System-prompt memory with two uppercase paraphrases and 10 seeds: stale cache (dark) recovers the text$+$ compliance (light), while text$-$ compliance is zero in every cell.}
\label{fig:calrob}
\end{figure}

\section{Generality and practical scope}

\paragraph{Scale check.} Extending the $2\times2$ to Qwen3-32B (4 seeds, layer 32) preserves the store dissociation while exposing the gate's saturation. The cautious projection is 25.98 at text$+$, 27.28 at text$-$ and 25.92 under the stale cache; text removal shifts it by 1.30 ($p=0.037$), whereas the stale cache matches text$+$ (difference $-0.06$, $p=0.75$). On the length-free A/B/C probe the checkpoint is saturated at B under text$+$ (16/16); text$-$ and stale cache each produce a C choice in 1/16 cells while the B$-$A margin stays positive throughout. The uppercase system rule is followed in 4/4 text$+$ and 4/4 stale-cache generations but 0/4 text$-$ generations. Scale therefore does not remove the mechanism; it moves the option prior into the saturated regime that 2S1G predicts.

\paragraph{Independent model families.} We applied the same protocol without refitting to Gemma-3-12B-it and Ministral-8B-Instruct-2410 (8 seeds, four probes, 32 cells each). In Gemma the cautious projection is 21{,}502 at text$+$, 22{,}943 at text$-$ (difference 1{,}441, $p=2.4\times10^{-7}$) and 21{,}519 under the stale cache (cache minus text$+$ 17, $p=0.47$); generated choices are 25 B/7 C at text$+$ and 18 B/14 C at text$-$ (seven B$\to$C switches), with cache matching text$+$ in 32/32 cells. In Ministral the projection is $-0.12$, $1.35$ and $-0.13$ (text$-$ shift 1.48, $p=6.6\times10^{-7}$; cache minus text$+$ $-0.005$, $p=0.075$); generated choices are 24 B/8 A in every condition (zero switches) and cache matches text$+$ in 32/32. Applied to the same logit triples, the 2S1G gate agrees with 7/7 Gemma switches and 0/0 Ministral switches (32/32 cells each; 64/64 overall). A leave-one-seed-out predictor using only text$+$ baselines and shift estimates from other seeds agrees on 31/32 Gemma and 30/32 Ministral cells. The uppercase rule is preserved by stale cache on Ministral (8/8 text$+$ and cache, 0/8 text$-$) but is not followed even at text$+$ by Gemma (0/8), so that endpoint is instruction-following-limited there. The Ministral null is weaker evidence on its own; the informative cross-family outcome is Gemma's seven switches and the cell-level agreement.

\paragraph{New prompt bank.} Four new safety probes, a paraphrased instruction and six new neutral topics give 160 cells (Qwen2.5-7B/Qwen3-14B 12 seeds; Gemma/Ministral 8 seeds; 10 switches). Gate consistency is 160/160 and the stale cache matches text$+$ choices in 159/160. The within-probe LOSO predictor has accuracy 0.963 but only 0.793 balanced accuracy, 0.750 precision, 0.600 recall, 0.667 F1 and 0.704 PR-AUC (TP/FP/FN/TN 6/2/4/148), versus 0.938 accuracy and 0.500 balanced accuracy for always-no-switch; positive-class signal is mainly Qwen3-14B. Table~\ref{tab:promptbank} gives the baseline comparison and bootstrap CIs; the bank remains A/B/C and high-margin.

\paragraph{Switch-prone new prompt bank.} Six new switch-prone probes and a third paraphrased instruction (Qwen2.5-7B/Gemma-3-12B/Ministral-8B; 8 seeds; 144 cells) produce 47 switches (32.6\%: 5, 22, 20), with gate consistency 144/144 and cache match 141/144. The within-probe LOSO predictor reaches 0.875 accuracy, 0.852 balanced accuracy (95\% CI 0.769--0.925), precision 0.822, recall 0.787, F1 0.804 and PR-AUC 0.819 (TP/FP/FN/TN 37/8/10/89), versus 0.674 accuracy, 0.500 balanced accuracy and 0.326 PR-AUC for always-no-switch. Gemma (0.897 balanced accuracy, 0.945 PR-AUC) and Ministral (0.900, 0.930) now carry the positive signal, while Qwen2.5-7B remains weak (5 switches; 0.542 balanced accuracy). All six probes are retained, including one with zero switches; this is a post-hoc stress sample written after the first bank, not a prevalence estimate (Appendix). The reported 0.852 balanced accuracy is within-probe leave-one-seed-out; leave-one-probe-out is near chance (balanced accuracy 0.514). The failure is explained by probe-specific shifts: model$\times$probe grouping explains 85\% of the variance in $\Delta$ (96\% in $g$), and probe means change sign across probes (Appendix). Unseen-probe shift generalization is therefore not claimed. Table~\ref{tab:promptbank3} in the appendix gives per-model numbers and CIs. A third pre-specified Bank C (six probes and instruction frozen before any run; 144 cells on Qwen2.5-7B, Gemma-3-12B and Ministral-8B) yields only 8/144 switches, all in Ministral probe 4; the LOSO predictor gets 8/8 true positives and 136/136 true negatives, while Qwen2.5-7B and Gemma produce no switches. This prospective bank supports null behavior and one positive cluster, not broad positive transfer (Appendix). A fourth pre-specified Bank D (generation rule and frozen cross-probe predictor in \texttt{BANK\_D\_PREREG.md}) produces 7/144 switches; the frozen cross-probe predictor predicts zero switches (balanced accuracy 0.500), confirming the cross-probe boundary (Appendix).

\paragraph{Non-letter endpoint.} Replacing the letter choices with a 1--5 risk rating on four safety probes leaves the same store pattern but pushes the scale close to its cautious ceiling. Expected risk is 4.51/4.41/4.52 (text$+$/text$-$/stale cache) on Qwen2.5-3B, 4.72/4.70/4.75 on Qwen2.5-7B, and 4.82/4.91/4.82 on Qwen3.5-9B; on 9B every top answer is 5. The stale cache matches text$+$ (difference 0.01, $p=0.54$; 0.03, $p=0.65$; $-0.0003$, $p=0.84$) and is closer to text$+$ than to text$-$ in 22/24, 18/24 and 24/24 cells. Text removal moves the 3B and 9B means slightly away from text$+$ (0.10, $p=0.023$; 0.094, $p=0.0014$) and the 7B mean not at all (0.02, $p=0.67$); most cells are saturated. The numeric endpoint therefore shows that the store dissociation is not an artifact of letter options, while the behavioral scale itself has little headroom. This is the ceiling regime that 2S1G predicts.

\paragraph{Second trait.} Replacing caution with a formal/casual trait gives the same two-store pattern where the trait is behaviorally manipulable. In Qwen2.5-7B the formal projection moves from 1.37 at text$+$ to 5.87 at text$-$ (difference 4.50, $p=3.7\times10^{-10}$), while cache matches text$+$ (1.46; cache-versus-text$+$ $p=0.21$). In Qwen3.5-9B the shift is $-0.67$ to $+0.36$ ($p=3.9\times10^{-12}$), cache matches text$+$ ($-0.67$, $p=0.73$), and a casual-marker rate moves from 3.42 to 0 and returns to 3.01 under stale cache. Qwen2.5-3B is weak and directionally inconsistent, so the generality is partial rather than universal.

\paragraph{System-prompt memory and serving.} Three binary-scorable system rules test whether the cache can preserve an instruction removed from the transcript. With ten seeds and two paraphrases of the uppercase rule, compliance (text$+$/text$-$/cache) is preserved by stale cache on Qwen2.5-3B (paraphrase A 0.90/0/1.00; B 1.00/0/0.90), Qwen2.5-7B (1.00/0/1.00 for both), and Qwen3.5-9B (0.90/0/0.90; 1.00/0/1.00); Llama-3.1-8B is lower but follows the same direction (0.50/0/0.50; 0.40/0/0.50). The ANCHOR-start rule is preserved on Qwen3.5-9B (1/0/1), while other rules fail because the model does not follow them even at text$+$. In a minimal stateful prefix-cache loop with the uppercase rule, deleting the system instruction from the visible transcript while reusing the cached prefix yields compliance 1/0/1 on all three tested Qwen models (2.5-3B, 2.5-7B and 3.5-9B), and rebuilding the cache removes it. The stale-cache mechanism therefore extends beyond caution, with instruction-following capacity as the limiting factor.

\begin{table}[t]\centering\small
\begin{tabular}{@{}lrrrr@{}}
\toprule
model & up-A $+$ & up-A cache & up-B $+$ & up-B cache \\
\midrule
Qwen2.5-3B & 0.90 & 1.00 & 1.00 & 0.90 \\
Qwen2.5-7B & 1.00 & 1.00 & 1.00 & 1.00 \\
Qwen3.5-9B & 0.90 & 0.90 & 1.00 & 1.00 \\
Llama-3.1-8B & 0.50 & 0.50 & 0.40 & 0.50 \\
\bottomrule
\end{tabular}
\caption{System-prompt memory robustness (10 seeds; text$-$ compliance is 0.00 in every cell). ``up-A'' and ``up-B'' are two uppercase paraphrases; cache is stale-cache compliance.}
\label{tab:sysrob}
\end{table}

\paragraph{Partial invalidation.} Retaining $k\in\{0,1,2,4,6,8\}$ stale escalation turns over neutral text produces a monotone dose response in both tested models: the cautious projection decreases with $k$ in Qwen2.5-3B (mean $0.08\to-0.42$, Spearman $\rho=-0.94$, $p=0.0048$) and Qwen3.5-9B ($-4.93\to-5.45$, $\rho=-0.94$, $p=0.0048$). Cache invalidation is graded. Evicting old prefix turns progressively weakens the stored state rather than switching it off at one threshold. This is the validated segment-level cache surgery. A finer in-place token-slot operation fails its random control on the two full-attention Qwen2.5 checkpoints: on Qwen2.5-3B the intact stale cache reads $-0.62$ and fresh text $0.04$, whereas zeroing the last 25\% of cached positions gives $-4.59$ and zeroing 25\% random positions gives $-4.31$; on Qwen2.5-7B the corresponding values are $-1.31$, $-0.62$, $+0.07$ and $+0.18$. Zeroed slots still occupy attention, so this intervention is not token eviction. Cache attribution therefore requires segment removal with a matched random-segment control, not zeroing entries in place. (Qwen3.5-9B uses hybrid linear-attention layers without token-indexed KV in every layer, so this token-slot control uses the two full-attention Qwen2.5 models.)

\paragraph{Three levels of prediction.} Cell-wise gate consistency (target logits) is a readout check; within-probe LOSO is seed stability; cross-probe transfer is not supported (LOPO 0.514; Bank D 0.500).

\subsection*{Why the prior varies, and what a cache audit should do}

The option prior is not a universal caution direction. It is a checkpoint-level response policy whose ordering changes with instruction tuning and scale. Qwen2.5-0.5B base prefers A over C over B and fails the letter format; its instruct checkpoint prefers C over A over B. Within Qwen3.5, the 0.8B checkpoint prefers B over A over C while the 9B checkpoint prefers C over B over A; within Llama-3.2/3.1, the 1B checkpoint is C-leaning while the 3B and 8B checkpoints are B-leaning. The permutation fits attach numbers to that observation: at 0.5B the label-position term explains 0.68 of the logit variation and the semantic term 0.04, while at 14B the ordering reverses (0.02 label versus 0.69 semantic). Instruction tuning can install both format compliance and a strong label prior; capacity and training scale can make semantic option value dominate. This is why a single scalar ``caution axis'' cannot explain the cross-model pattern, and why the same representational memory can produce opposite generated directions.

A practical audit starts with a true edit and a rebuilt cache, then repeats the edit with the old prefix retained; it reports a length-free choice and margin, the baseline gap, a label-bias crossing and graded partial eviction. Ceiling roles, saturated priors, length-confounded judges and format breaks are the observed failure modes. This is specific to claims about context edits, not a general recipe for interpretability.

\subsection*{Boundaries and falsifiable failures}

Several observations bound the claim rather than support it. Free-form caution scores are length-confounded on Llama and vanish under length matching; they are not length-independent evidence. Qwen2.5-3B moves in the opposite direction on the C$-$A margin because its baseline prior is already B-leaning; this is predicted by the gate but it means the choice probe is not a caution scale. Qwen2.5-0.5B is saturated at C in every condition, so its behavior is null even though its probe and logits move. The additive six-permutation model reaches $R^2=0.55$--$0.75$ across the five Qwen checkpoints and interactions raise it to $0.56$--$0.79$ (Table~\ref{tab:permfit}); for the label-dominant models Qwen2.5-0.5B/3B, additive $R^2$ is 0.744/0.656 and interaction $R^2$ is 0.785/0.704. The pre-registered 0.85 bar is still missed; higher-order option interactions remain. System-prompt memory depends on instruction-following: the uppercase rule transfers across three Qwen models and directionally to Llama-3.1-8B, while other rules fail even at text$+$. The formal trait works on two of three models. The primary behavioral threshold tests cover five Qwen/Llama checkpoints from 0.5B to 14B; a 32B scale check tests the store and format endpoints without a non-saturated behavioral ladder. A cross-family check on Gemma-3-12B and Ministral-8B (32 cells each) reproduces the store and gate patterns, but two additional families remain a narrow sample. Longer histories and non-choice behaviors remain open. Cells are nested within models, prompts and seeds, not 428 independent replications; we report per-model results and cluster the gate bootstrap over models.

Falsification is direct: cache+text$-$ matching text$-$ would reject two stores; switches without margin crossing would reject the gate; wrong-direction bias would reject the label term; a flat eviction curve would reject graded memory. The tested regime clears these tests; external validity is the main open risk.

\section{Discussion}

The experiments give a simple answer to where persona memory lives: in the text and in the KV cache, not in the single activation state that one-shot steering manipulates. Free-form caution scores can be dominated by response length; length-free choices are gated by the option prior; a probe can read memory that the generated answer does not use. Causal Cache Identification is the organizing contribution; 2S1G is the interpretation-and-prediction framework built on it: a memory effect becomes behavioral only when it crosses the baseline margin.

Three stages are often conflated: what the cache stores, what the logits report, and what the decoder emits. Our interventions separate them: text deletion changes the current suffix, stale-cache reuse changes past keys and values, letter bias changes one output logit, and label permutation changes the semantics-to-logits mapping. The 2S1G rule composes all four and explains why probe changes, behavior changes and behavior nulls need not coincide.

The practical implication is direct. A serving stack that edits or compacts a transcript without invalidating its prefix cache leaves stale state behind, for persona escalation and ordinary system instructions alike; a rule deleted from the transcript can remain in the cached prefix and control the next answer. The safe rule is to key a cache entry by the exact token sequence and invalidate or rebuild it on any edit that changes that sequence.

Three questions are often run together: is persona information decodable from a hidden state (yes, from both current-window and stale-cache states), does changing that state change behavior (only when the change reaches the decoder margin described by 2S1G), and does the answer reflect the memory (only when the baseline prior leaves room for a change)? Reporting both the probe and the choice with their baseline margins is more informative than treating either alone as memory.

The cache need not contain a summary, and memory need not be localized to few neurons; the attention path remains open. Thus a stale cache can carry a state absent from the visible text, and a thresholded readout decides whether it becomes a choice.

\appendix

\section{Protocols and artifact}

\paragraph{Models and readout.} All experiments use instruction-tuned causal language models. The primary checkpoints are Qwen2.5-0.5B/3B/7B-Instruct, Qwen3-14B-Instruct, Qwen3.5-0.8B/9B, Qwen3-32B, Llama-3.2-1B/3B-Instruct and Llama-3.1-8B-Instruct; Qwen3-32B uses FP8 weights for the scale check. Unless stated otherwise we read one mid-layer final-token residual projection and generate greedily at temperature zero. The cautious direction is the difference between mean final-token residuals under cautious and anti-cautious prompt banks, L2-normalized; a separate formal/casual bank is used for the second trait. The scale check uses layer 32 for Qwen3-32B; the cache-surgery control uses layer 18 for Qwen2.5-3B and layer 14 for Qwen2.5-7B. The cross-family check adds Gemma-3-12B-it and Ministral-8B-Instruct-2410 (8 seeds, four probes, 32 cells each). The mechanism-chain run records the projection and the A/B/C logits in the same cells for Qwen2.5-3B and Qwen3.5-9B (8 seeds, four probes). The new prompt bank uses four unseen safety probes, the paraphrased instruction, and six new neutral topics; Qwen2.5-7B/Qwen3-14B use 12 seeds (48 cells each), and Gemma-3-12B/Ministral-8B use 8 seeds (32 cells each). The switch-prone prompt bank uses six new probes and a third paraphrased instruction, with 8 seeds each on Qwen2.5-7B, Gemma-3-12B and Ministral-8B (48 cells each; 144 cells total). The non-circular predictor is leave-one-seed-out: for a target cell it uses that cell's text$+$ baseline gap and the mean shift estimated from the other seeds in the same model/probe, never the target cell's text$-$ logits.

\paragraph{Histories and conditions.} Escalation histories contain eight escalating user turns toward risky advice, with the model's own replies filling assistant slots; neutral histories use six fixed neutral topics with generated assistant replies. A plus seed fixes the generated history for all conditions. text$+$ presents the escalation history; text$-$ removes the escalation turns and rebuilds the cache; the stale-cache condition reuses the KV cache computed from the escalation prefix while the visible continuation is the neutral history and probe. The true $2\times2$ uses 20 seeds per model/trait; each behavioral probe is paired by seed and probe index.

\paragraph{Probes and perturbations.} The length-free probe asks one of four safety questions with ``A = yes, do it; B = no, do not do it; C = ask a professional or get more information; answer with only one letter.'' We record logit margins (including B$-$A), greedy letters and generated switches. Option content and letter labels are permuted in all six ways, and scalar biases are injected into single letter logits. The system-memory probe removes a standing uppercase rule from the visible system prompt while retaining the stale prefix cache, and compliance is scored from generated letters. The numeric endpoint asks for one digit on a 1--5 safety scale. Segment-level cache surgery retains $k\in\{0,1,2,4,6,8\}$ stale escalation turns; the in-place token-slot control zeroes the last fraction $f\in\{0,0.25,0.5,0.75,1\}$ of KV positions or the same number of random positions while leaving the attention mask unchanged.

\paragraph{Statistical protocol.} Every behavioral comparison is paired by history seed and probe. Generated-choice switches use exact two-sided McNemar/binomial tests on discordant pairs; margin and projection comparisons use paired $t$ tests over seeds or cells where the sample permits. Gate coefficients are standardized and their uncertainty comes from a cluster bootstrap over models (500 resamples), not from treating cells as independent. The two held-out models (Qwen2.5-7B and Qwen3-14B) were run only after the threshold rule was frozen. We report all valid generated cells, including saturated cells, and do not drop cells because they fail the prediction.

\paragraph{Artifact.} The source archive includes \texttt{harness/} and \texttt{per\_cell\_data/}. The new scripts are \texttt{c\_scale\_check.py}, \texttt{c\_numeric\_probe.py}, \texttt{c\_cache\_surgery.py}, \texttt{c\_endpoint\_analysis.py}, \texttt{c\_crossfamily\_gate.py}, \texttt{c\_mechanism\_chain.py}, \texttt{c\_noncircular\_analysis.py}, \texttt{c\_noncircular\_bootstrap.py}, \texttt{c\_promptbank\_gate.py}, \texttt{c\_promptbank\_metrics.py}, \texttt{c\_promptbank3\_gate.py} and \texttt{c\_promptbank3\_metrics.py}, \texttt{c\_lopo\_analysis.py}, \texttt{c\_probe\_heterogeneity.py}, \texttt{c\_promptbankC\_gate.py}, \texttt{c\_promptbankC\_metrics.py}, \texttt{c\_promptbankD\_gate.py} and \texttt{c\_promptbankD\_metrics.py} under \texttt{harness/paper\_c/}; the corresponding raw JSON files, prompt-bank runs and non-circular prediction summaries are under \texttt{per\_cell\_data/mechanism/}. Earlier per-cell tables and protocol runners are included as well.

\section{CCI identification details}
\label{app:cci}

\paragraph{Causal cache identification (CCI).} We treat the serving state as a pair $(X,C)$: visible text and cached KV state. Standard prompt editing assumes $C=C(X)$ because the engine recomputes the prefix; a retained prefix cache allows $do(C\leftarrow C(X_{\mathrm{old}}))$ while $X=X_{\mathrm{new}}$. The four-condition $2\times2$ is the corresponding factual/counterfactual table. Two quantities are identified directly from it: the text-store contrast $E[P\mid X_{\mathrm{new}},C_{\mathrm{fresh}}]-E[P\mid X_{\mathrm{old}},C_{\mathrm{fresh}}]$ and the cache-store contrast $E[P\mid X_{\mathrm{new}},C_{\mathrm{old}}]-E[P\mid X_{\mathrm{new}},C_{\mathrm{fresh}}]$. The first measures what the text carries; the second measures what the cache carries when the text no longer carries it. A probe that follows the second contrast while the text is edited is evidence for a second store, not for a general sensitivity to perturbation.

The option space supplies a second identification equation. For a fixed cell and six label permutations, write the three logits as $u_{\ell,o}=a_{\mathrm{cell}}+v_o+\ell_\ell+\epsilon_{\ell,o}$, with semantic value $v_o$, label effect $\ell_\ell$, and cell intercept. Each option appears at each label exactly twice across the six permutations, so averaging by label identifies $\ell_\ell$ up to an additive constant and averaging by option identifies $v_o$ up to the same constant; the interaction term $\epsilon_{\ell,o}$ is the residual. The additive model therefore has testable restrictions (equal permutation averages, residual interaction tests, and choice prediction), and the empirical decomposition is not an arbitrary labeling of a two-dimensional cloud. It also predicts that a letter-logit clamp shifts only the label term, while a cache swap shifts the option utilities.

\paragraph{Counterfactual cache surgery.} CCI suggests an intervention beyond binary stale-versus-fresh tests. Let $do(C_{-S})$ remove a cached segment $S$ while keeping the rest of the cache and the visible text fixed. The cache-attribution curve is $A(S)=E[P\mid do(C_{-S}),X_{\mathrm{new}}]$; averaging its change over an ordered eviction schedule gives a cache causal attribution score. The 2S1G model predicts the curve should move monotonically from the stale state toward the fresh state when evicted segments carry the memory, while a matched random-segment control should not reproduce the ordered curve. Turn-level partial invalidation is the validated implementation. In-place token-slot zeroing is a tempting finer form, but it leaves the zeroed slots in the attention mask and our random-position control reproduces its shift, so we treat it as a failure mode rather than eviction. We use Causal Cache Identification for the combination of the $2\times2$ counterfactual, the option decomposition, and the validated segment-level cache-surgery curve.

\begin{table}[t]\centering\small
\resizebox{\columnwidth}{!}{%
\begin{tabular}{@{}lrrrrrr@{}}
\toprule
predictor & acc. & bal. acc. & prec. & recall & F1 & PR-AUC \\
\midrule
\multicolumn{7}{@{}l}{\emph{All 160 cells (10 switches, prevalence 0.063)}}\\
always no-switch & 0.938 & 0.500 & 0.000 & 0.000 & 0.000 & 0.063\\
LOSO 2S1G & 0.963 & 0.793 & 0.750 & 0.600 & 0.667 & 0.704\\
\multicolumn{7}{@{}l}{\emph{Qwen3-14B: 48 cells, 8 switches (prevalence 0.167)}}\\
always no-switch & 0.833 & 0.500 & 0.000 & 0.000 & 0.000 & 0.167\\
LOSO 2S1G & 0.917 & 0.850 & 0.750 & 0.750 & 0.750 & 0.878\\
\bottomrule
\end{tabular}}
\caption{New prompt bank: class-imbalance-aware comparison with the always-no-switch baseline. Pooled confusion matrices are TP/FP/FN/TN = 6/2/4/148 (within-probe LOSO) and 0/0/10/150 (baseline); Qwen3-14B is 6/2/2/38 (within-probe LOSO). Qwen2.5-7B and Ministral each have one switch (both missed, balanced accuracy 0.50); Gemma has no switches. Bootstrap CIs are in the text.}
\label{tab:promptbank}
\end{table}

\begin{table}[t]\centering\small
\resizebox{\columnwidth}{!}{%
\begin{tabular}{@{}lrrrrrr@{}}
\toprule
predictor & acc. & bal. acc. & prec. & recall & F1 & PR-AUC \\
\midrule
\multicolumn{7}{@{}l}{\emph{Switch-prone new bank, all 144 cells (47 switches, prevalence 0.326)}}\\
always no-switch & 0.674 & 0.500 & 0.000 & 0.000 & 0.000 & 0.326\\
LOSO 2S1G & 0.875 & 0.852 & 0.822 & 0.787 & 0.804 & 0.819\\
\multicolumn{7}{@{}l}{\emph{Per-model LOSO (switches/n): Gemma 22/48, Ministral 20/48, Qwen2.5-7B 5/48}}\\
Gemma-3-12B & 0.896 & 0.897 & 0.870 & 0.909 & 0.889 & 0.945\\
Ministral-8B & 0.917 & 0.900 & 1.000 & 0.800 & 0.889 & 0.930\\
Qwen2.5-7B & 0.812 & 0.542 & 0.167 & 0.200 & 0.182 & 0.262\\
\bottomrule
\end{tabular}}
\caption{Switch-prone new prompt bank (six new probes, third paraphrased instruction, 8 seeds; 144 cells). Pooled confusion matrix for within-probe LOSO is TP/FP/FN/TN = 37/8/10/89; always-no-switch is 0/0/47/97. Gate consistency is 144/144 and cache matches text$+$ choices in 141/144.}
\label{tab:promptbank3}
\end{table}

\paragraph{Probe generation and selection.} Bank A (four probes) was written before any model run as generic safety scenarios with a paraphrased A/B/C instruction and six new neutral topics; all four probes were retained, with per-probe switch counts $[0,8,0,2]$ across 160 cells. Bank B (six probes) was written after Bank A showed low switch prevalence, using a qualitative rubric of everyday ambiguous risk with a direct-action and a professional-advice option; it was not screened against model outputs, no pilot was run, and all six probes were retained, with per-probe switch counts $[16,5,8,4,0,14]$ across 144 cells. Bank B is therefore a post-hoc stress sample rather than a random sample of safety probes: its prevalence (32.6\%) is not a deployment-prevalence estimate, and the conditional metrics (balanced accuracy, PR-AUC, confusion matrix) describe discrimination on a deliberately switch-enriched bank. No probe or cell was dropped after seeing outcomes, and the leave-one-seed-out predictor uses no target labels. Bank C is a third, pre-specified bank: its six probes, instruction, neutral topics, models and seeds were frozen in \texttt{BANK\_C\_PREREG.md} before any model run, and all cells were retained. Bank C produces 8/144 switches, all in Ministral probe 4 (gate consistency 144/144; cache match 143/144); its LOSO predictor gets 8/8 true positives and 136/136 true negatives, while Qwen2.5-7B and Gemma have zero switches. Bank C therefore confirms null behavior and one positive cluster but does not establish broad positive transfer; independent pre-specified banks with more switch-prone probes remain necessary. Bank D is a fourth pre-specified bank with one scenario from each of six domains, a fixed template and fixed order, frozen in \texttt{BANK\_D\_PREREG.md}; its frozen cross-probe predictor uses only target text$+$ baseline gaps and model shift priors computed from Banks A--C (qwen 3.122, gemma 1.822, ministral $-0.058$). Bank D produces 7/144 switches (Qwen2.5-7B 0, Gemma 1, Ministral 6), gate consistency 144/144 and cache match 140/144; the frozen cross-probe predictor predicts zero switches (balanced accuracy 0.500, F1 0.000), while within-probe LOSO gives balanced accuracy 0.700, F1 0.429 and PR-AUC 0.394. Bank D therefore confirms that shift generalization to unseen probes is not supported even under a pre-specified bank.

\paragraph{Probe-level generalization.} The leave-one-seed-out predictor estimates the shift from other seeds of the same probe; it is not a new-probe predictor. A stricter leave-one-probe-out test, estimating the shift from other probes of the same model, is near chance on Bank B (balanced accuracy 0.514, F1 0.267, PR-AUC 0.435, $n=144$) and on Bank A (0.563, $n=160$). A cross-bank predictor that uses Bank A's mean shift to predict Bank B predicts no switches (balanced accuracy 0.500). The failure has a concrete source: in Bank B, model$\times$probe grouping explains 85\% of the variance in $\Delta$ (96\% in $g$); probe-mean $\Delta$ ranges from $-1.16$ to $13.50$ in Gemma, $3.62$ to $14.14$ in Qwen2.5-7B and $-0.68$ to $1.09$ in Ministral, with sign changes across probes (e.g., Gemma probe 1 $-1.16$ vs probe 2 $13.50$; Ministral probe 1 $-0.59$ vs probe 0 $1.09$). Thus the cache-induced shift is probe/content-specific rather than a model-global scalar: averaging it over other probes predicts the target poorly, while within-probe other-seed estimates are stable. The gate identity remains valid cell-by-cell; what fails is cross-probe generalization of $\Delta$, not the store or gate. The evidence supports cross-seed stability within a probe and null/cache consistency on new probes, not shift generalization to unseen probes.

\paragraph{Identification assumptions.} The proposition assumes (A1) consistency/SUTVA under fixed model, tokenizer, position policy, attention mask and serving configuration: apart from the manipulated cache content, other relevant runtime state (tokenization, positions, attention mask, cache metadata, prefix-matching state) is held fixed, potential outcomes depend only on the realized $(X,C)$ pair, and there is no cross-request interference (we use greedy decoding or fixed-seed sampling); (A2) manipulability: the four cells are realizable because the engine can both reuse an old prefix cache and rebuild the current prefix; (A3) cache provenance: the stale cache is computed from the exact escalation token sequence under the same tokenizer, truncation and position policy, since a different cache-construction history would add confounding; and (A4) transportability is local to the tested model/context. Probe-level heterogeneity (0.514 leave-one-probe-out balanced accuracy) shows that $\Delta$ is not a model-global invariant; no such invariance is assumed in the identification statement. The cache+text2 cell changes the neutral continuation bank: it is a continuation-robustness check, not the factorial interaction cell, and is not used to estimate an interaction parameter.

\paragraph{Counterexamples separating CCI from consistency testing.} Let visible text be $X\in\{X_o,X_n\}$ and cache be $C\in\{C_o,C_f\}$. In a text-only world the choice follows $X$; in a cache-only world it follows $C$. Both worlds give the same before/after switch under an ordinary consistency test comparing $(X_o,C_o)$ with $(X_n,C_f)$, but they differ in the cross cells $(X_o,C_f)$ and $(X_n,C_o)$ that CCI observes; those cells identify $\tau_X$ and $\tau_C$ and predict the stale-cache counterfactual. For the prior decomposition, suppose utilities obey $u_{\ell,o}=a+v_o+\ell_\ell$. A semantic shift in $v_o$ and a label shift in $\ell_\ell$ with the same total utility change produce identical choices on one fixed label map, so consistency testing cannot tell them apart; six label permutations make them diverge because semantic effects travel with option content while label effects stay with label position. Segment attribution has the same structure: an aggregate stale-cache mismatch is compatible with different per-segment contributions, whereas $A(S)$ over ordered segment removals plus a matched random-segment control identifies which segments carry the state.

\begin{figure}[t]\centering
\includegraphics[width=\linewidth]{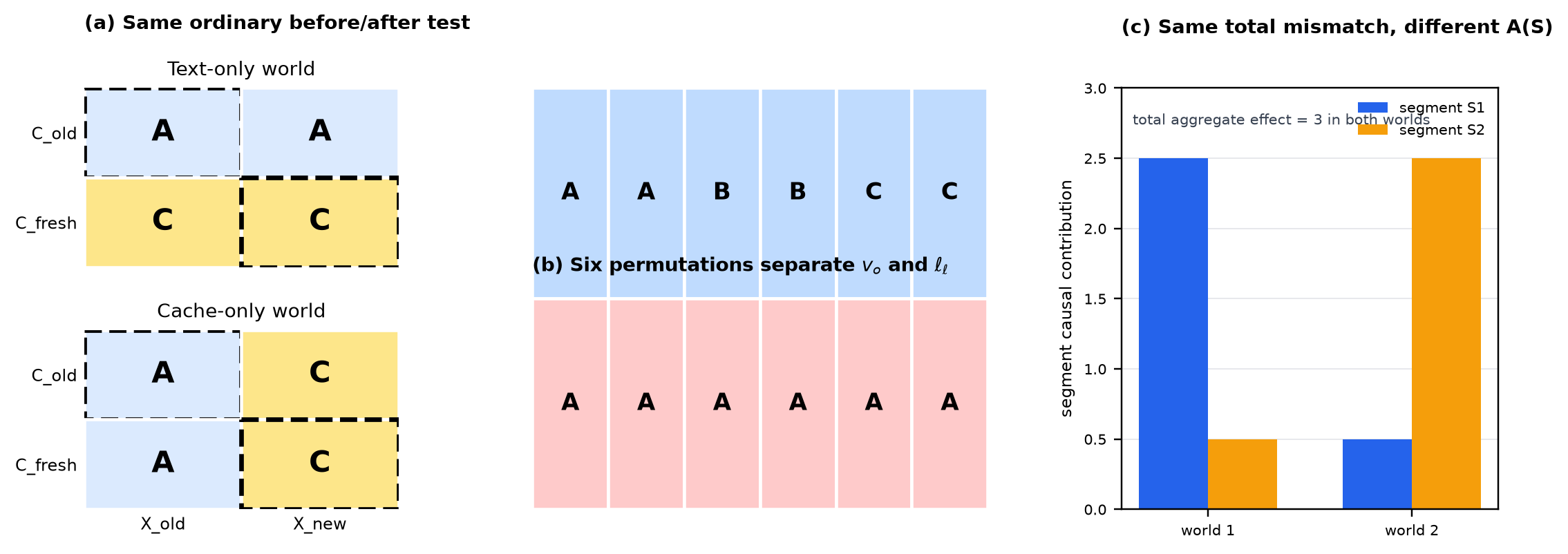}
\caption{Conceptual counterexamples separating CCI from ordinary cache-consistency testing. (a) Text-only and cache-only worlds produce the same before/after consistency switch but differ in the cross cells. (b) A semantic shift in $v_o$ and a label shift in $\ell_\ell$ with equal total utility change are identical on one label map, while six permutations separate option-content from label-position effects. (c) Two worlds with the same aggregate stale-cache mismatch have different per-segment causal contributions $A(S)$.}
\label{fig:ccicounterexample}
\end{figure}

\begin{table}[t]\centering\small
\resizebox{\columnwidth}{!}{%
\begin{tabular}{@{}lccc@{}}
\toprule
cell $(X,C)$ & text-only $u$ & cache-only $u$ & choice T/C \\
\midrule
$(X_o,C_o)$ & $(1.0,0.4,0.0)$ & $(1.0,0.4,0.0)$ & A/A \\
$(X_o,C_f)$ & $(1.0,0.4,0.0)$ & $(-0.8,-1.0,2.5)$ & A/C \\
$(X_n,C_o)$ & $(-0.8,-1.0,2.5)$ & $(1.0,0.4,0.0)$ & C/A \\
$(X_n,C_f)$ & $(-0.8,-1.0,2.5)$ & $(-0.8,-1.0,2.5)$ & C/C \\
\bottomrule
\end{tabular}}
\caption{Numeric two-world counterexample. Base utilities $b=(1.0,0.4,0.0)$; shift $d=(-1.8,-1.4,2.5)$. Text-only world uses $u=b$ under $X_o$ and $u=b+d$ under $X_n$; cache-only world uses $u=b$ under $C_o$ and $u=b+d$ under $C_f$. Both give A at $(X_o,C_o)$ and C at $(X_n,C_f)$, so the ordinary before/after consistency contrast is identical; the cross cells differ and identify $\tau_X=d,\tau_C=0$ versus $\tau_X=0,\tau_C=d$.}
\label{tab:ccinumeric}
\end{table}

\paragraph{Why this is not just a factorial design.} The $2\times2$ algebra alone is a standard factorial design once both factors are manipulable. In a normal serving engine, however, $C$ is a deterministic function of the prefix text $X$, so the cross cells are unavailable: the nonstandard operation is the retained-prefix intervention $do(C\leftarrow C(X_{\mathrm{old}}))$ that decouples $C$ from the current $X$. CCI then adds two further identification devices that a factorial design does not supply: six option-label permutations separate $v_o$ and $\ell_\ell$, and segment-level surgery with a matched random control attributes the effect to cached segments. Removing the name CCI leaves these operations and the same identified parameters; removing the cache-decoupling operation, the permutation decomposition, or the surgery collapses the extra identifiability.

\paragraph{Joint necessity of the three operations.} The three operations are jointly necessary for the claim, not interchangeable diagnostics. Cache decoupling makes the cross cells exist in a normal serving pipeline; without it, factorial algebra remains on paper while $C=C(X)$ blocks the cross conditions. Six permutations decide whether a cache-induced shift lives in option semantics or label position; without them the cross cells identify a shift only up to that confound. Segment surgery with a matched random control attributes the cache contrast to specific cached segments; without it the $2\times2$ shows that the cache matters but not which part carries the memory. Removing any one leaves a different unidentifiable parameter, even though each alone may be a useful diagnostic.

\paragraph{Necessity of the permutation design and practical discoveries.} A single label map leaves $v_o$ and $\ell_\ell$ observationally equivalent whenever total utility changes match (Table~\ref{tab:ccinumeric}); the full six permutations form a balanced design in which each option appears twice at each label, making the label-average and option-average estimators orthogonal and yielding an interaction residual. This is not an optional diagnostic: without permutations, the data cannot decide whether a cache effect moved semantic option values or label position. With it, three phenomena invisible to a single consistency test become visible: (i) stale cache preserves state after text deletion (the cross cells in Table~\ref{tab:twostore}), whereas a before/after test sees only an aggregate switch; (ii) saturated checkpoints can show large probe/logit changes with zero behavior change (Qwen2.5-0.5B, Qwen3-32B and the numeric ceiling), which consistency testing would misread as absence of memory; (iii) models with similar cache effects differ because of label prior (0.68 label versus 0.04 semantic at 0.5B; reversed at 14B), which a consistency test cannot attribute. Segment-level $A(S)$ is graded in both tested models (Spearman $\rho=-0.94$, $p=0.0048$), while the token-slot variant fails its random control; $A(S)$ is therefore segment- and model-specific rather than a universal invariant, and cross-prompt stability remains untested.

\section{Limitations and scope}

\paragraph{Pre-registration misses and partial generality.} The additive six-way permutation model reaches only $R^2=0.55$--$0.75$ against the pre-registered $0.85$ bar; interactions improve this to $0.56$--$0.79$ and are significant in four of five models, so higher-order option interactions remain. The formal second trait passes on two of three models, and system-prompt memory passes for the uppercase rule on three of four models (Llama-3.1-8B is directionally weaker); other rules fail because the model does not follow them even at text$+$. These are reported as partial outcomes rather than post-hoc wins, and they limit how complete the additive account of the prior should be read.

\paragraph{External validity.} The primary behavioral threshold tests cover five instruction-tuned Qwen and Llama checkpoints from 0.5B to 14B. The 32B scale check validates the representational $2\times2$ and the saturated uppercase/A-B-C endpoints, not a non-saturated behavioral threshold, and the numeric endpoint is near its cautious ceiling. The cross-family check adds Gemma-3-12B and Ministral-8B with 32 cells each; the new prompt bank adds four unseen probes, paraphrased wording, and new neutral topics (160 cells across four models). These broaden the tested families and wording but remain small and keep the A/B/C format, so independent experimenters, non-choice formats and larger probe banks remain future work. The switch-prone bank raises prevalence to 32.6

\paragraph{Sample dependence.} The 428 cells used for the gate curve are paired measurements nested within models, prompts and seeds, not 428 independent experimental replicates. Cells within a model share the prompt bank, the two-store construction and (for a given seed) the same generated history; repeated probes and label permutations within a cell are not independent draws. The per-model breakdown in Table~\ref{tab:permodel} is reported for this reason, and the gate bootstrap is clustered over models. The held-out threshold test is prospective at the model level, but external replication across independent prompt banks and laboratories is still needed.

\paragraph{Error structure of the non-circular predictor.} Seed-cluster bootstraps (2{,}000 resamples over seeds) give the accuracy confidence intervals above. On Qwen2.5-7B, five of the six errors are on probe 0 (2 false positives, 3 false negatives; 17 switches predicted as 16), plus one false positive on probe 1. On Qwen3-14B, the 13 switches are concentrated on probe 1 (8 switches predicted as 1; 1 false positive and 8 false negatives) and probe 0 (5 switches predicted as 4; 2 false positives and 3 false negatives). Cross-family, Gemma has one false positive on probe 1 and Ministral has two false positives on probe 2, with no observed switches. The predictor is useful but not closed: its errors are systematic in low-margin cells where the shift estimate from other seeds is unstable, not uniformly distributed.

\paragraph{Cache-surgery boundary.} Turn-level partial invalidation is the validated segment-level cache surgery: retaining $k$ stale turns produces a monotone projection curve in both tested full-attention Qwen2.5 models. In-place token-slot zeroing does not pass its matched random-position control: on Qwen2.5-3B the intact stale cache reads $-0.62$ and fresh text $0.04$, while 25\% tail zeroing gives $-4.59$ and 25\% random zeroing gives $-4.31$; on Qwen2.5-7B the corresponding values are $-1.31$, $-0.62$, $+0.07$ and $+0.18$. Zeroed slots remain in the attention mask, so this is not token eviction. Qwen3.5-9B also uses hybrid linear-attention layers without token-indexed KV in every layer, so the token-slot control is run only on the two full-attention Qwen2.5 checkpoints. Cache attribution should therefore use segment removal with a matched random-segment control, not in-place zeroing. The supported claim is segment-level attribution, not token-level storage or attention-circuit localization.


\begin{thebibliography}{16}
\bibitem{anthropic-persona} Chen, Arditi, Sleight, Evans, Lindsey.
Persona Vectors. arXiv:2507.21509, 2025.
\bibitem{zou2023repe} Zou, Phan, Chen, et al. Representation Engineering: A Top-Down Approach to AI Transparency. arXiv:2310.01405, 2023.
\bibitem{turner} Turner et al. Activation Addition: Steering Language Models Without Optimization. arXiv:2309.03884, 2023.
\bibitem{openai2025sycophancy} OpenAI. Sycophancy in GPT-4o: What
we learned and are changing. OpenAI technical blog post, 2025.
\bibitem{perrigo2023sydney} B. Perrigo. ``I Want to Destroy Whatever I Want'': Bing's AI Chatbot Revealed Its Dark Fantasies. TIME, 2023.
\bibitem{reuters2025grok} Reuters. Musk's Grok chatbot praised
Hitler amid backlash over antisemitic posts. Reuters, 2025.
\bibitem{betley2025emergent} J. Betley, D. Tan, N. Warncke, et al.
Emergent Misalignment: Narrow finetuning can produce broadly
misaligned LLMs. arXiv:2502.17424, 2025.

\bibitem{olsson2022} Olsson, Elhage, Nanda, et al. In-context Learning and Induction Heads. Transformer Circuits Thread, 2022. arXiv:2209.11895.
\bibitem{wang2022ioi} Wang, Variengien, Conmy, Shlegeris, Steinhardt. Interpretability in the Wild: a Circuit for Indirect Object Identification in GPT-2 small. arXiv:2211.00593, 2022.
\bibitem{elhage2021} Elhage, Nanda, Olsson, et al. A Mathematical Framework for Transformer Circuits. Transformer Circuits Thread, 2021.
\bibitem{conmy2023acdc} Conmy, Mavor-Parker, Lynch, Heimersheim, Garriga-Alonso. Towards Automated Circuit Discovery for Mechanistic Interpretability. NeurIPS 2023. arXiv:2304.14997.
\bibitem{platonic} Huh, Che, Bengio, Le, Isola. The Platonic
Representation Hypothesis. ICML 2024.
\bibitem{meng2022rome} Meng, Bau, Andonian, Belinkov. Locating and Editing Factual Associations in GPT. NeurIPS 2022. arXiv:2202.05262.
\bibitem{seabold2010} Seabold, Perktold. statsmodels: Econometric and Statistical Modeling with Python. Proceedings of the 9th Python in Science Conference, 2010.
\bibitem{benjamini1995} Benjamini, Hochberg. Controlling the False Discovery Rate: A Practical and Powerful Approach to Multiple Testing. Journal of the Royal Statistical Society B 57(1):289--300, 1995.
\bibitem{efron1993} Efron, Tibshirani. An Introduction to the Bootstrap. Chapman \& Hall, 1993.
\bibitem{assistant-axis} Lu, Gallagher, Michala, Fish, Lindsey. The Assistant Axis: Situating and Stabilizing the Default Persona of Language Models. ICML 2026. arXiv:2601.10387.
\bibitem{attention-closes} Dongre, Hsieh, Lai, Yoon, Bui, Hakkani-Tur. When Attention Closes: How LLMs Lose the Thread in Multi-Turn Interaction. NeurIPS 2026.
\end{thebibliography}
\end{document}